%% file: main_RAL.tex
\documentclass[letterpaper, 10 pt, conference]{ieeeconf}
\IEEEoverridecommandlockouts
\usepackage{graphicx}
\usepackage{amsmath,amssymb}
\usepackage{xcolor}
\usepackage[hidelinks]{hyperref}
\usepackage{tikz}
\usetikzlibrary{arrows.meta,calc,positioning}

\usepackage[caption=false,font=footnotesize]{subfig}

\begin{document}

\title{\LARGE \bf D2-OGM: Dual-Domain Occupancy Grid Mapping}
\author{\normalsize%
  Yongsheng~Han,~\textit{Student Member,~IEEE,}
~Geert~Leus,~\textit{Fellow,~IEEE}
~and~Raj~Thilak~Rajan,~\textit{Senior Member,~IEEE}
  \thanks{This work is partially funded by the European Commission Key Digital Technologies Joint Undertaking - Research and Innovation (HORIZON-KDT-JU-2023-2-RIA), under grant agreement No 101139996, the ShapeFuture project - ``Shaping the Future of EU Electronic Components and Systems for Automotive Applications.'' All authors are with Signal Processing Systems, Department of Microelectronics,
  Delft University of Technology, 2628~CD Delft, The~Netherlands
  (e-mail: \{y.han, g.j.t.leus, r.t.rajan\}@tudelft.nl). An open-source implementation is available at \url{https://github.com/asil-lab/D2-OGM}.}
  \thanks{This work has been submitted to the IEEE for possible publication. Copyright may be transferred without notice, after which this version may no longer be accessible.}
}

\maketitle

\begin{abstract}
Occupancy grid mapping for LiDAR has to handle two different domains. The measurements are typically generated as range returns along angularly sampled rays, while the final bird's-eye-view (BEV) occupancy map is usually represented on a Cartesian ground plane for metric reasoning, planning, and spatial regularisation. We propose \textsc{D2-OGM}, a dual-domain occupancy grid mapping method that jointly optimises a polar ray-observation domain and a Cartesian BEV map domain. In the polar domain, a polar forward sensor model predicts the distribution of LiDAR returns over azimuth--range bins, preserving the near-to-far ordering of range measurements. To regularise occupied support, instead of only visible return boundaries, the ray-stop probabilities are derived from a latent polar occupancy field. In the Cartesian domain, a latent BEV map carries geometric regularisers that encourage compact and spatially coherent occupancy. A sparse overlap-consistency term couples the polar and Cartesian latent fields, allowing ray-aligned observation fitting and Cartesian map regularisation to be optimised jointly. Experiments on the nuScenes dataset compare \textsc{D2-OGM} with Cartesian occupancy-grid baselines and a fixed polar ablation. The results show that the proposed joint optimisation improves occupied-support recovery and scan-space consistency, as compared to the Cartesian baselines. Compared with the fixed polar ablation, joint optimisation recovers more complete occupied support.
\end{abstract}


\input{sections/01_introduction.tex}

\input{sections/02_preliminaries.tex}
\input{sections/03_method.tex}

\input{sections/04_experiments.tex}
\input{sections/05_conclusion.tex}
\bibliographystyle{IEEEtran}
\bibliography{refs}

\end{document}

%% file: sections/01_introduction.tex
\section{Introduction}
\label{sec:intro}

Occupancy grid mapping remains a fundamental representation of the ego environment in robotics and autonomous driving. It converts range observations into a compact and interpretable spatial map that can be used for planning, safety checking, calibration, and other geometric inference tasks~\cite{moravec1985highres,elfes1989occupancy,shi2025gridcentric,defauw2023vehicle}.
In modern driving systems, this map is often built from LiDAR, radar, cameras, or fused perception outputs. In this paper, we focus on LiDAR-based occupancy mapping, where the measurements are naturally organised as range returns along angularly sampled rays.

Classical occupancy mapping methods estimate this map on a Cartesian grid using inverse sensor models (ISM) and recursive fusion~\cite{thrun2003learning,thrun2005probabilistic}. The Cartesian grid is convenient for ground-plane output, metric reasoning, and spatial regularisation. However, modelling LiDAR observations on a Cartesian grid requires rendering rays onto grid cells through ray traversal, endpoint assignment, and often sub-cell weighting~\cite{bresenham1965algorithm,amanatides1987voxel,siddon1985fast,yguel2006gpu,homm2010gpu}.
Several works improve Cartesian occupancy maps by adding stronger spatial structure.
For example, Gaussian-process occupancy maps use spatial correlation to propagate occupancy estimates~\cite{ocallaghan2012gpom}, Bayesian learning of occupancy grids relaxes the independent-cell assumption in occupancy updates~\cite{robbiano2020bayesian}, and pattern-coupled sparse Bayesian learning exploits sparsity and spatial dependencies to recover compact occupied support~\cite{onen2024clusteredsparsity,zhai2025sparsityfusion}.
However, we observe that the same Cartesian lattice is often used for two different purposes i.e., it approximates the ordered ray-wise sensing process, and also supports metric regularisation of the final occupancy map.

On the other hand, polar representations better match the angular--range sampling geometry of sensors such as LiDAR and radar.
In LiDAR perception, range-image representations keep the native scan layout explicit~\cite{milioto2019rangenet++}, cylindrical partitions better match the radial geometry and density variation of outdoor scans~\cite{zhu2021cylindrical}, and polar sectors reduce wasted computation in streaming LiDAR perception~\cite{chen2021polarstream}.
These works suggest that polar coordinates are a natural space to describe LiDAR sensing.
However, the final map is typically required in a Cartesian ground-plane representation, where spatial regularization can be applied more effectively and downstream planning algorithms are easier to implement.

In this work, we are motivated by a simple observation: LiDAR occupancy estimation contains two different roles that need not share the same discretisation.
One role is to explain the range return of each LiDAR ray, namely the range at which a visible surface generates a return~\cite{thrun2003learning,shankar2020mrfmap}.
These returns are generated along angularly sampled rays with a near-to-far order, so the corresponding return probabilities are naturally described in polar coordinates. The other role is to produce the final occupancy map, where spatial priors on object support and downstream planning are naturally defined on a Cartesian ground plane. This creates a mismatch between the sensor-aligned observation model and the Cartesian map prior.

We address this mismatch with a dual-domain formulation. In the polar domain,
we fit a histogram of observed range returns over azimuth--range bins.
In the Cartesian domain, we impose geometric regularisers that encourage sparse and spatially coherent structure on the map.
A consistency term measures the mismatch between the two latent maps over overlapping cells, enabling joint inference that respects the ordered structure of range measurements while producing a Cartesian occupancy map.

Our contributions are as follows:
\begin{itemize}
    \item We propose \textsc{D2-OGM} (Dual-Domain Occupancy Grid Mapping), a role-separated dual-domain occupancy grid mapping framework for LiDAR BEV occupancy estimation. The framework jointly optimises a polar ray-observation domain and a Cartesian BEV map domain through overlap consistency.

    \item We introduce a latent support-to-boundary parameterisation for ray-stop modelling. Instead of regularising ray-stop probabilities directly, we represent a latent polar support field and derive visible stopping probabilities from its one-sided radial boundary response.

    \item We validate \textsc{D2-OGM} on the nuScenes dataset against Cartesian ISM~\cite{thrun2005probabilistic} and 2D NDT~\cite{schulz2018efficient}, and include a fixed polar domain ablation to isolate the role of joint optimisation. The results show that joint optimisation improves occupied-support recovery and scan-space consistency compared with the Cartesian baselines. Compared with the fixed polar ablation, joint optimisation recovers more complete occupied support.
\end{itemize}

The rest of the paper is organised as follows. Section~\ref{sec:prelim} reviews Cartesian inverse sensor models and forward sensor models for range measurements, and it introduces the notation used in the paper. Section~\ref{sec:method} presents our dual-domain formulation. Section~\ref{sec:experiments} reports the experimental results, and Section~\ref{sec:conclusion} concludes the paper.

%% file: sections/02_preliminaries.tex
\section{Preliminaries}
\label{sec:prelim}

In this section, we review the two sensor models that form the basis of our method.
The standard choice is an inverse sensor model on a Cartesian ground-plane grid. It is simple and efficient, but the near-to-far causality of the measurement is only handled indirectly through scan rendering. A forward sensor model instead predicts where a range measurement should occur from a latent map, making the ordered structure along each ray explicit. Our method follows this forward-model route, but uses a polar observation space, where the range return is much simpler to express than on a Cartesian grid.

We use two ground-plane discretisations. The Cartesian grid has $H$ rows and $W$ columns, giving $HW$ Cartesian cells. The polar grid has $N$ azimuth bins and $R$ range bins, giving $NR$ polar cells. Bold uppercase letters denote grid-valued arrays, and bold lowercase letters denote stacked vectors. The operator $\operatorname{vec}(\cdot)$ stacks an array column-wise. For a vector $\mathbf{v}$, $\|\mathbf{v}\|_1=\sum_i |v_i|$ and $\|\mathbf{v}\|_2=(\sum_i v_i^2)^{1/2}$. For a square matrix $\mathbf{A}$, $\operatorname{diag}(\mathbf{A})$ extracts its diagonal vector; for a vector $\mathbf{v}$, $\operatorname{Diag}(\mathbf{v})$ denotes the diagonal matrix with $\mathbf{v}$ on the diagonal.

\subsection{Cartesian inverse sensor model}
\label{sec:cartesian_background}

Traditionally, occupancy mapping pipelines represent the scene on a Cartesian ground-plane grid and update the cells with an inverse sensor model. Let $O_j\in\{0,1\}$ denote the occupancy state of Cartesian cell $j\in\{1,\ldots,HW\}$.
Given range measurements $z_{1:t}$ acquired from known sensor poses $\xi_{1:t}$, the objective is to estimate the posterior occupancy probability $p(O_j=1\mid z_{1:t},\xi_{1:t})$. The collection of these cell-wise posterior probabilities forms the Cartesian occupancy map.
Under the standard conditional-independence approximation, occupancy grid mapping reduces to independent Bayesian updates per cell and is often written in log-odds form~\cite{thrun2005probabilistic}. Let $\ell_{t,j}$ denote the log-odds of $p(O_j=1\mid z_{1:t},\xi_{1:t})$, then the update is
\begin{equation}
\label{eq:logodds_update}
\ell_{t,j}
=
\ell_{t-1,j}
+
\log\frac{p(O_j=1\mid z_t,\xi_t)}{1-p(O_j=1\mid z_t,\xi_t)}
-
\ell_0.
\end{equation}
Here, $z_t$ is the current range measurement and $\xi_t$ is the sensor pose, which is treated as known. The inverse sensor probability $p(O_j=1\mid z_t,\xi_t)$ is set to $p_{\mathrm{free}}$ for cells traversed before the return, to $p_{\mathrm{occ}}$ for the return cell, and to the prior $p_0$ for cells that are not updated, where $p_{\mathrm{free}}<p_0<p_{\mathrm{occ}}$. The prior log-odds are $\ell_0=\log\!\left(p_0/(1-p_0)\right)$, and all cells are initialised with $\ell_{0,j}=\ell_0$. For $p_0=0.5$, the initial log-odds are zero.

For a single range measurement, the inverse beam model assigns free-space evidence to cells along the beam up to the measured return, occupied evidence to the endpoint cell, and leaves cells beyond the return unchanged because they are occluded~\cite{thrun2005probabilistic}. In practice this rule is implemented by scan rendering on a square grid. The rendering step determines which cells are traversed, which cell receives the hit evidence, and how the evidence is weighted.

\begin{figure}[t]
\centering
\subfloat[Cartesian grid\label{fig:ism_cartesian}]{
    \resizebox{0.47\linewidth}{!}{\input{tikz/preliminaries/cartesian_inverse_update.tex}}
}
\hfill
\subfloat[Polar grid\label{fig:ism_polar}]{
    \resizebox{0.47\linewidth}{!}{\input{tikz/preliminaries/polar_inverse_update.tex}}
}
\caption{A single range update viewed on Cartesian and polar grids.}

\label{fig:ism_and_discretization}
\end{figure}
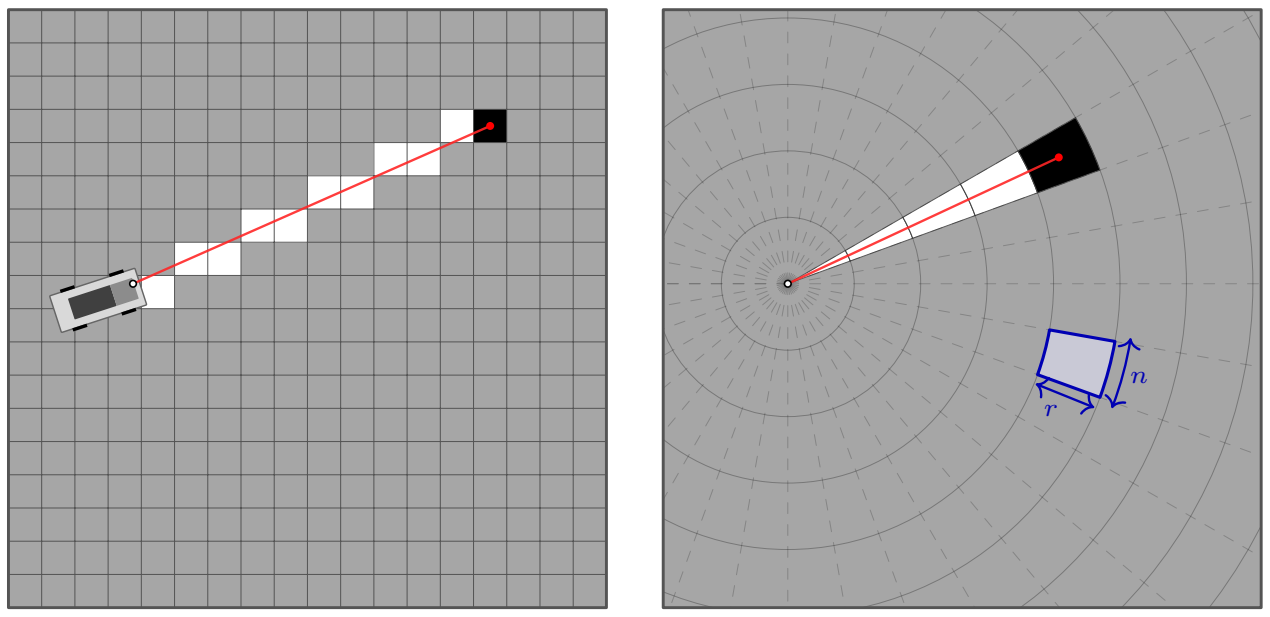

Figure~\ref{fig:ism_and_discretization} compares how a single range update is interpreted on the Cartesian and polar grids. In the Cartesian view, the key challenge is to identify which map cells the ray passes through before it hits an obstacle. In the polar view, the propagation order of each ray is explicit, i.e., for a fixed azimuth, the range bins are already arranged from near to far.

\subsection{Forward sensor models for range measurements}
\label{sec:forward_sensor_view}

\begin{figure*}[t]
    \centering
    \subfloat[Cartesian bird's eye view (BEV)\label{fig:vbs_cartesian}]{
        \includegraphics[height=0.155\textwidth]
        {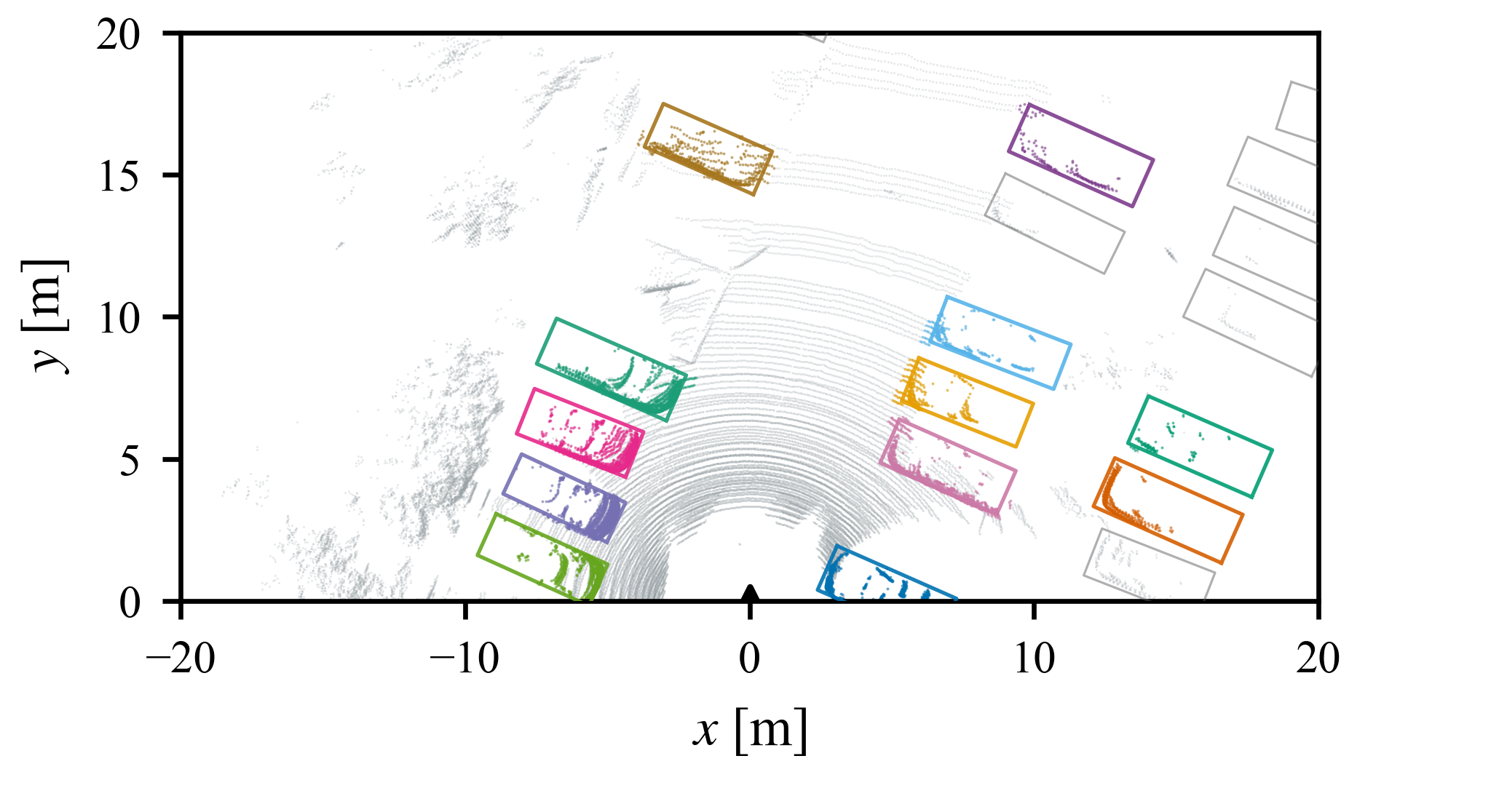}
    }
    \hfill
    \subfloat[Polar ray view\label{fig:vbs_polar}]{
        \includegraphics[height=0.155\textwidth]
        {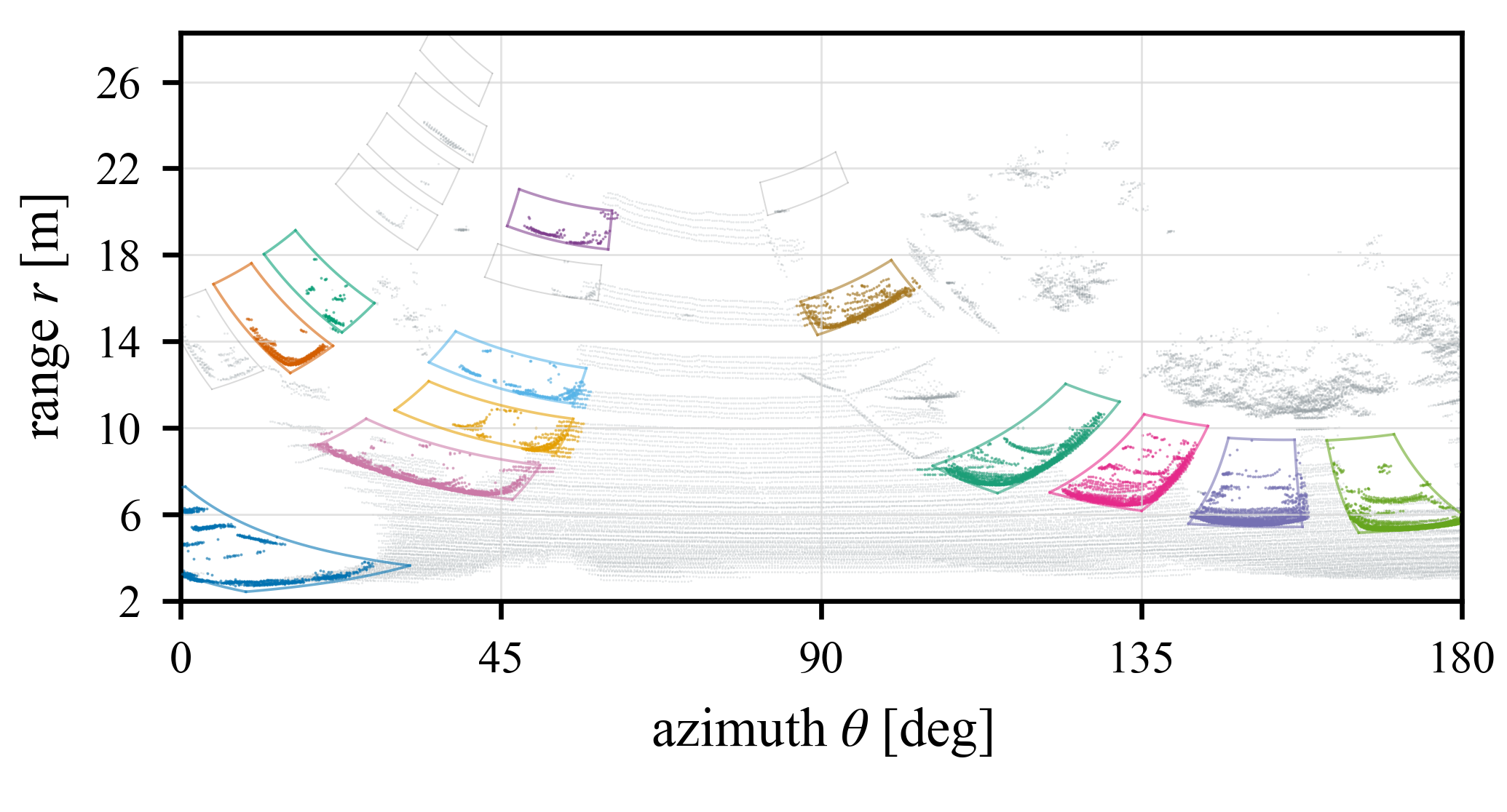}
    }
    \hfill
    \subfloat[Estimated support\label{fig:vbs_support}]{
        \includegraphics[height=0.155\textwidth]
        {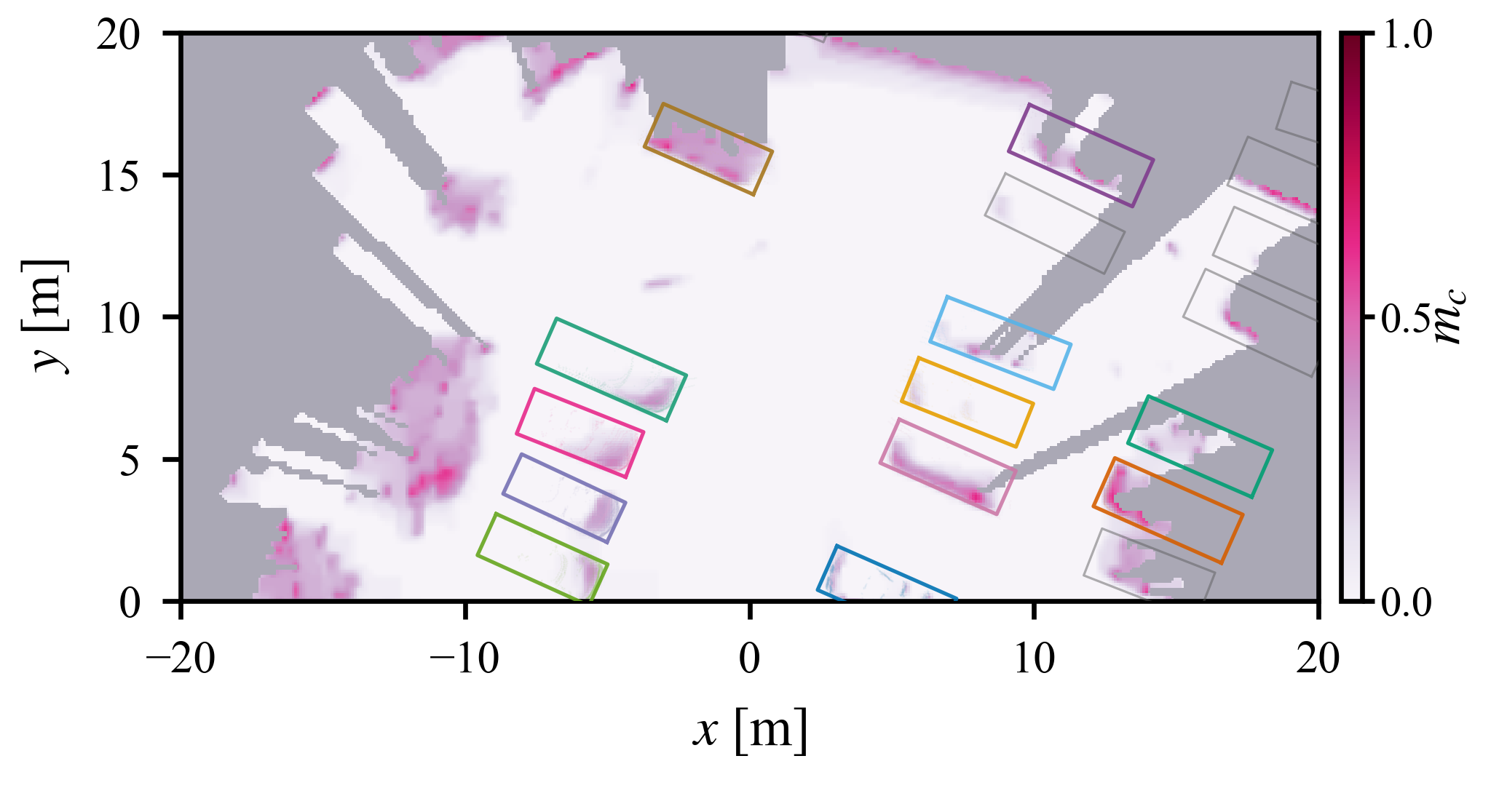}
    }
    \vspace{-0.4em}
    \caption{Visible returns and occupied support for nuScenes scene-0916~\cite{caesar2020nuscenes}.}
    \label{fig:visible_boundary_support}
    \vspace{-0.7em}
\end{figure*}
Forward sensor models predict the distribution of a measurement from a candidate scene representation and therefore make the causal structure of range sensing explicit. For range measurements, the key property is simple: a ray that stops early cannot reach farther cells on the same ray. This is exactly the structure that is hidden in a standard inverse update but becomes explicit in a forward model.

More precisely, for the range measurement $z_t$ and known sensor pose $\xi_t$ introduced above, let $\mathcal S$ denote the candidate scene representation. The model assigns the likelihood $p(z_t\mid\mathcal S,\xi_t)$ to the observed measurement.
One possible representation is the binary occupancy grid $\mathcal S=\{O_j\}_{j=1}^{HW}$, composed of the cell states $O_j\in\{0,1\}$  in inverse sensor model. Classical forward mapping combines this representation with a probabilistic sonar measurement model~\cite{thrun2001forward,thrun2003learning}.
Differentiable rendering uses a continuous occupancy representation of $\mathcal S$ to render LiDAR and free-space observations~\cite{khurana2022differentiable}.

Figure~\ref{fig:ism_and_discretization} also helps explain this difference. In the Cartesian view, a forward model follows the same ray traversal as the inverse model, but instead of assigning updates directly to grid cells, it predicts where the ray stops along the ordered list of traversed cells.

For a range measurement $z_t$ acquired at pose $\xi_t$, suppose that the discretised return lies in the $K$th Cartesian cell along the ray. Let $j_1,\ldots,j_K$ denote the cells from the sensor to this return, ordered from near to far. For $k=1,\ldots,K$, let $q_{t,k}$ denote the probability that the ray stops at $j_k$ after reaching it.
The probability that the ray stops at the $K$th cell is
\begin{equation}
\label{eq:cart_forward_sensor}
p_{t,K}
=
q_{t,K}
\prod_{k=1}^{K-1}
(1-q_{t,k}).
\end{equation}

Assuming independent measurements, the stopping probabilities $q_{t,k}$ are estimated by maximising the product of the corresponding return probabilities $p_{t,K}$ over all observations.
This forward formulation makes the near-to-far causality explicit, but the likelihood is still tied to a Cartesian ray-rasterisation rule that decides which cells are traversed, how they are ordered, and where the return is assigned.

Polar coordinates simplify this formulation. As shown in the polar view of Figure~\ref{fig:visible_boundary_support}, spinning LiDAR measurements are naturally indexed by azimuth and range. In a polar grid, each azimuth bin forms an ordered chain of range bins. If a return is assigned to bin $(n,r)$, then the ray must have passed through bins $(n,1),\ldots,(n,r-1)$ before stopping at $r$. This makes the pass-through structure explicit without Cartesian ray rasterisation. This is why polar and cylindrical views are common in LiDAR perception~\cite{chen2021polarstream,zuo2023pointocc}. In this paper, we use the polar coordinates to describe the observations, while the final occupancy map remains on a Cartesian grid where geometric priors are easier to impose. The next section places the conditional stopping probabilities on a polar range grid and uses them to predict return-count intensities.

%% file: tikz/preliminaries/cartesian_inverse_update.tex
\begin{tikzpicture}[
    x=1cm,
    y=1cm,
    scale=0.32,
    line cap=round,
    line join=round
]
  \tikzset{
    ogmUnknown/.style={
        fill=black!35
    },
    ogmFree/.style={
        fill=white
    },
    ogmOcc/.style={
        fill=black
    },
    ogmGrid/.style={
        draw=black!67,
        line width=0.25pt
    },
    ogmBorder/.style={
        draw=black!67,
        line width=0.8pt
    },
    ogmRay/.style={
        draw=red!85,
        line width=0.65pt,
        opacity=0.9
    },
    ogmHit/.style={
        fill=red,
        draw=none
    }
  }

  \def\N{18}
  \def\SensorX{3.75}
  \def\SensorY{9.75}
  \def\HitX{14.50}
  \def\HitY{14.50}

  \def\FreeCells{%
    4/9,%
    5/10,%
    6/10,%
    7/11,%
    8/11,%
    9/12,%
    10/12,%
    11/13,%
    12/13,%
    13/14%
  }

  \path[ogmUnknown]
    (0,0) rectangle (\N,\N);

  \foreach \x/\y in \FreeCells {
    \path[ogmFree]
      (\x,\y) rectangle ++(1,1);
  }

  \path[ogmOcc]
    (14,14) rectangle ++(1,1);

  \draw[ogmGrid]
    (0,0) grid (\N,\N);

  \draw[ogmBorder]
    (0,0) rectangle (\N,\N);

  \coordinate (sensor) at (\SensorX,\SensorY);
  \coordinate (hit) at (\HitX,\HitY);

  \begin{scope}[
      shift={(2.70,9.25)},
      rotate=18
  ]
    \path[
        draw=black!60,
        fill=black!15,
        rounded corners=0.25
    ]
      (-1.35,-0.58) rectangle (1.35,0.58);

    \path[
        fill=black!75,
        rounded corners=0.18
    ]
      (-0.85,-0.33) rectangle (0.48,0.33);

    \path[
        fill=black!45,
        rounded corners=0.18
    ]
      (0.48,-0.33) rectangle (1.18,0.33);

    \path[fill=black]
      (-1.00,-0.66) rectangle (-0.55,-0.56);

    \path[fill=black]
      (0.55,-0.66) rectangle (1.00,-0.56);

    \path[fill=black]
      (-1.00,0.56) rectangle (-0.55,0.66);

    \path[fill=black]
      (0.55,0.56) rectangle (1.00,0.66);
  \end{scope}

  \draw[ogmRay]
    (sensor) -- (hit);

  \path[ogmHit]
    (hit) circle[radius=0.12];

  \path[
      fill=white,
      draw=black,
      line width=0.45pt
  ]
    (sensor) circle[radius=0.10];
\end{tikzpicture}

%% file: tikz/preliminaries/polar_inverse_update.tex
\begin{tikzpicture}[x=1cm,y=1cm,scale=0.32,line cap=round,line join=round]
  \tikzset{
    ogmUnknown/.style={fill=black!35},
    ogmFree/.style={fill=white},
    ogmOcc/.style={fill=black},
    ogmBorder/.style={draw=black!67,line width=0.8pt},
    ogmRing/.style={draw=black,line width=0.25pt,opacity=0.28},
    ogmSpoke/.style={draw=black,line width=0.22pt,opacity=0.20,dashed},
    ogmCell/.style={draw=black!65,line width=0.22pt},
    ogmRay/.style={draw=red!85,line width=0.65pt,opacity=0.9},
    ogmHit/.style={fill=red,draw=none},
    selectedCell/.style={fill=blue!10,fill opacity=0.55,draw=blue!70!black,line width=0.85pt},
    anno/.style={draw=blue!70!black,line width=0.65pt},
    annoText/.style={font=\scriptsize,text=blue!70!black,inner sep=0pt}
  }

  \def\N{18}
  \def\SensorX{3.75}
  \def\SensorY{9.75}
  \def\BinRange{2}
  \def\HitAngleStart{20}
  \def\HitAngleEnd{30}
  \def\HitBin{5}

  \path[ogmUnknown] (0,0) rectangle (\N,\N);
  \coordinate (sensor) at (\SensorX,\SensorY);

  \begin{scope}
    \clip (0,0) rectangle (\N,\N);
    \begin{scope}[shift={(sensor)}]
      \foreach \k in {1,2,3,4} {
        \pgfmathsetmacro{\rin}{(\k-1)*\BinRange}
        \pgfmathsetmacro{\rout}{\k*\BinRange}
        \path[ogmFree,ogmCell]
          (\HitAngleStart:\rin)
          arc[start angle=\HitAngleStart,end angle=\HitAngleEnd,radius=\rin]
          -- (\HitAngleEnd:\rout)
          arc[start angle=\HitAngleEnd,end angle=\HitAngleStart,radius=\rout]
          -- cycle;
      }

      \pgfmathsetmacro{\hitRin}{(\HitBin-1)*\BinRange}
      \pgfmathsetmacro{\hitRout}{\HitBin*\BinRange}
      \path[ogmOcc,ogmCell]
        (\HitAngleStart:\hitRin)
        arc[start angle=\HitAngleStart,end angle=\HitAngleEnd,radius=\hitRin]
        -- (\HitAngleEnd:\hitRout)
        arc[start angle=\HitAngleEnd,end angle=\HitAngleStart,radius=\hitRout]
        -- cycle;

      \foreach \rho in {2,4,...,18} {
        \draw[ogmRing] (0,0) circle[radius=\rho];
      }
      \foreach \theta in {-180,-170,...,180} {
        \draw[ogmSpoke] (0,0) -- ++(\theta:20);
      }

      \draw[ogmRay] (0,0) -- (25:9);
      \path[ogmHit] (25:9) circle[radius=0.12];

      \def\CellAStart{-20}
      \def\CellAEnd{-10}
      \def\CellRin{8}
      \def\CellRout{10}
      \path[selectedCell]
        (\CellAStart:\CellRin)
        arc[start angle=\CellAStart,end angle=\CellAEnd,radius=\CellRin]
        -- (\CellAEnd:\CellRout)
        arc[start angle=\CellAEnd,end angle=\CellAStart,radius=\CellRout]
        -- cycle;

      \draw[anno,<->]
        (-21:10.45)
        arc[start angle=-21,end angle=-9,radius=10.45];
      \node[annoText] at (-15:10.95) {$n$};

      \draw[anno,<->] (-22:8.05) -- (-22:9.95);
      \node[annoText,anchor=east] at (-25:9.0) {$r$};

    \end{scope}
  \end{scope}

  \draw[ogmBorder] (0,0) rectangle (\N,\N);
  \path[fill=white,draw=black,line width=0.45pt] (sensor) circle[radius=0.10];
\end{tikzpicture}

%% file: sections/03_method.tex
\section{Proposed dual-domain method}
\label{sec:method}

We now introduce the \textsc{D2-OGM}, a dual-domain formulation for LiDAR occupancy mapping. The polar domain explains where returns occur along rays, while the Cartesian domain represents the occupied support used as the final BEV map.
Concretely, in the polar domain, the polar forward sensor model uses a latent field to predict how return counts are distributed along each ray~\cite{thrun2003learning,shankar2020mrfmap}.
In the Cartesian domain, a second latent field carries the geometric regularisers for the final BEV occupancy map.
A soft overlap term couples the two latent maps, so the polar return fit and the Cartesian map regularisation can influence each other during optimisation.

Using the range measurements $z_{1:t}$ and the known sensor poses $\xi_{1:t}$ defined in Section~\ref{sec:cartesian_background}, we register the returns to the reference frame and build a polar histogram $\mathbf{Y}=[y_{n,r}] \in \mathbb{R}_+^{N\times R}$, where $n$ indexes azimuth bins, $r$ indexes range bins, and $y_{n,r}$ counts the returns assigned to bin $(n,r)$. We stack this histogram as
\begin{equation}
\label{eq:y_vec}
\mathbf{y}=\operatorname{vec}(\mathbf{Y})\in\mathbb{R}_+^{NR}.
\end{equation}

We also define a source vector $\mathbf{x}_0\in\mathbb{R}_+^{NR}$ as the source-count input to the near-to-far recursion. Ideally, the first range block of $\mathbf{x}_0$ would contain the number of rays emitted in each azimuth bin. This quantity is not directly available from the point cloud, and not every emitted ray produces a return. We therefore set $x_{n,0}=\sum_{r=1}^{R}y_{n,r}$ to the observed per-azimuth return count and set all remaining entries of $\mathbf{x}_0$ to zero.

The remainder of this section is organised as follows. We first introduce the polar forward sensor model and the ray-fitting loss. We then define the latent polar occupancy field and its boundary parameterisation, followed by the Cartesian latent map and the soft polar--Cartesian coupling. Finally, we describe the Cartesian regularisers and combine all terms into the joint optimisation objective.

\subsection{Polar forward sensor model}
\label{sec:ray_model}

\subsubsection{Ray stop probabilities}
We model return formation using conditional ray-stop probabilities $b_{n,r}\in[0,1]$.  For a ray that has reached bin $(n,r)$, $b_{n,r}$ is the probability that it stops and generates a return, while $1-b_{n,r}$ is the probability that it continues to the next range bin. Thus $b_{n,r}=0$ means full pass-through, and $b_{n,r}=1$ means that every arriving ray stops. These probabilities are expected to be high near visible front boundaries, because occupied interiors behind the first surface do not generate additional returns along the same ray. We collect all $b_{n,r}$ into the vector $\mathbf{b}=\operatorname{vec}([b_{n,r}])\in[0,1]^{NR}$.

\subsubsection{Near-to-far recursion}

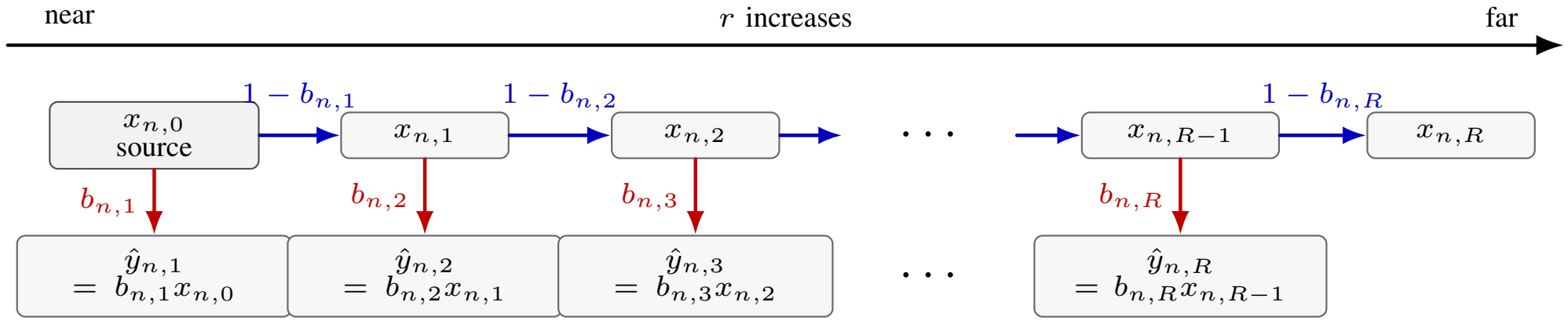
\begin{figure*}[t]
    \centering
    \input{tikz/method/ray_stop_recursion.tex}
    \caption{Ray-stop recursion along one azimuth.}
    \label{fig:ray_stop_recursion}
\end{figure*}

Let $x_{n,r}$ denote the expected ray count that remains after passing through the first $r$ range bins on azimuth $n$. In particular, $x_{n,0}$ is the source ray count for azimuth $n$. For $r=1,\dots,R$, we use the following stop/continue recursion:
\begin{align}
\hat{y}_{n,r} &= b_{n,r}\,x_{n,r-1}, \label{eq:ray_hit}\\
x_{n,r} &= (1-b_{n,r})\,x_{n,r-1}. \label{eq:ray_transmit}
\end{align}
Using the same polar ordering as $\mathbf y$, we stack the predicted counts in~\eqref{eq:ray_hit} as $\hat{\mathbf y}(\mathbf b)=\operatorname{vec}([\hat y_{n,r}])\in\mathbb R_+^{NR}$.
Here, $\hat{y}_{n,r}$ is the expected number of returns generated at bin $(n,r)$, while $x_{n,r}$ is the expected number of rays continuing beyond that bin. This recursion enforces near-to-far causality: once a ray stops, it cannot contribute to farther bins. Figure~\ref{fig:ray_stop_recursion} illustrates this recursion on a single azimuth and incremental rings. The source ray count $x_{n,0}$ reaches the first bin, a portion $b_{n,1}x_{n,0}$ stops and forms $\hat{y}_{n,1}$, and the remainder continues as $x_{n,1}$. The same pattern then repeats outward along the ray.

\subsubsection{Stacked operator form}

The aforementioned process can also be written in matrix form. Define the radial shift operator $\mathbf{S}_N\in\{0,1\}^{NR\times NR}$ that shifts a stacked vector by one ring along the same angle bin, i.e.,
\begin{equation}
\label{eq:S_N_definition}
\mathbf{S}_N=
\begin{bmatrix}
\mathbf{0}_{N\times(NR-N)} & \mathbf{0}_{N\times N}\\[2pt]
\mathbf{I}_{NR-N} & \mathbf{0}_{(NR-N)\times N}
\end{bmatrix}.
\end{equation}
Denoting $\mathbf{D}_b=\operatorname{Diag}(\mathbf{b})$, the predicted stacked hit counts then admit the finite path expansion
\begin{align}
\label{eq:yhat_series}
\hat{\mathbf{y}}(\mathbf{b})
&=
\sum_{r=0}^{R-1}
\mathbf{D}_b
\bigl(\mathbf{S}_N(\mathbf{I}-\mathbf{D}_b)\bigr)^r
\mathbf{x}_0 \nonumber \\
&=
\mathbf{D}_b
\bigl(\mathbf{I}-\mathbf{S}_N(\mathbf{I}-\mathbf{D}_b)\bigr)^{-1}
\mathbf{x}_0 .
\end{align}

\begin{figure*}[t]
    \centering
    \input{tikz/method/polar_operator.tex}
    \caption{A selected ray in the polar grid, its entries in $\mathbf{Y}$ and $\mathbf{y}=\operatorname{vec}(\mathbf{Y})$, and the corresponding diagonal entries in $\mathbf{D}_b$.}
    \label{fig:polar_operator_view}
\end{figure*}
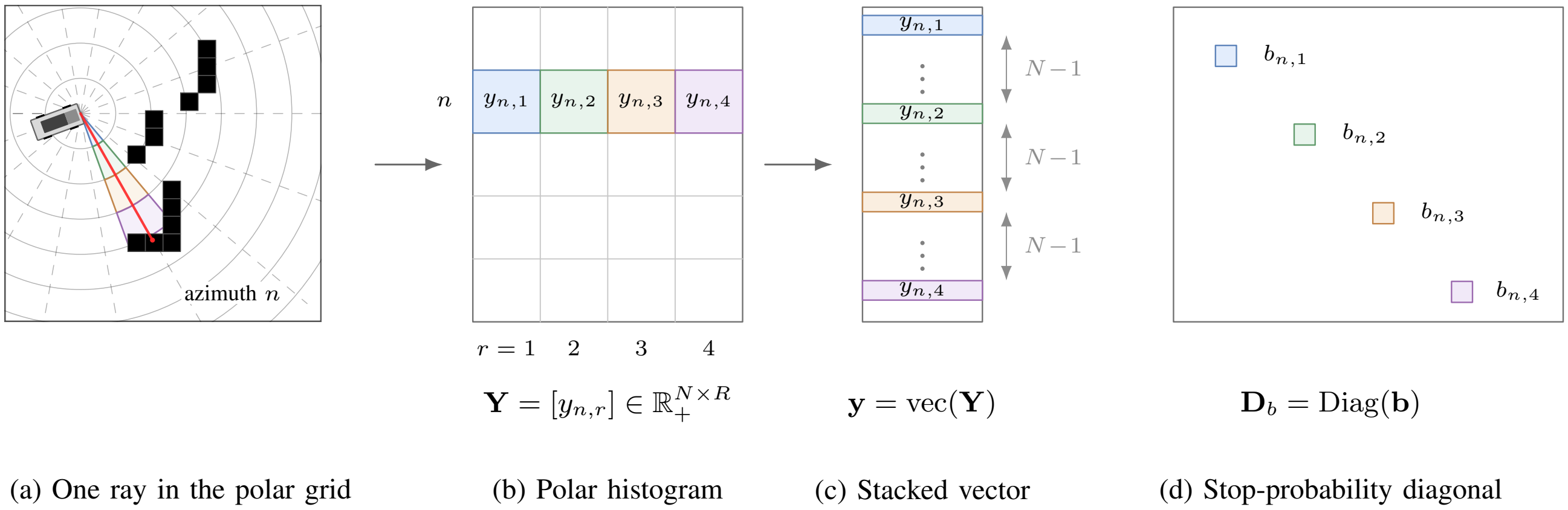

Each application of $\mathbf{S}_N$ shifts the stacked representation by one range bin along the same azimuth. Since the grid contains $R$ range bins,
$\bigl(\mathbf{S}_N(\mathbf{I}-\mathbf{D}_b)\bigr)^R=\mathbf{0}$,
so the inverse in~\eqref{eq:yhat_series} is equivalent to the finite path expansion. Figure~\ref{fig:polar_operator_view} illustrates how one selected ray is arranged in $\mathbf{Y}$ and $\mathbf{y}$ and aligned with the corresponding diagonal entries of $\mathbf{D}_b$.

\subsubsection{Ray fitting loss}

We denote the observed polar return-count histogram by $\mathbf y$ and the corresponding model-predicted mean counts by $\hat{\mathbf y}(\mathbf b)$.
We treat $\hat y_{n,r}$ as the Poisson intensity of the aggregated in-grid return count $y_{n,r}$ and fit the predicted and observed histograms with the normalised form of the Poisson deviance~\cite{baker1984clarification}. Dropping constants independent of the model gives
\begin{equation}
\label{eq:ray_loss}
\begin{aligned}
\mathcal L_{\mathrm{ray}}(\mathbf b)
&=
\frac{2}{\max(\mathbf 1^\top \mathbf y,1)}
\sum_i
\Bigg[
\hat y_i(\mathbf b)-y_i  \\
&\qquad\qquad
+
y_i\log
\frac{y_i+\epsilon}{\hat y_i(\mathbf b)+\epsilon}
\Bigg].
\end{aligned}
\end{equation}
This loss encourages the predicted return counts to match the observed counts in the polar bins. The normalisation by $\mathbf{1}^{\top}\mathbf y$ keeps the ray-fitting term comparable across frames with different numbers of returns, and $\epsilon>0$ is used for numerical stability. Here, $i$ is the linear index corresponding to polar bin $(n,r)$ in the stacked representation.

\subsection{Latent polar field and boundary parameterisation}
\label{sec:latent_to_boundary}

The polar forward sensor model predicts returns from stop probabilities $\mathbf b$ and describes visible stopping evidence along each ray~\cite{thrun2003learning,shankar2020mrfmap}. A physical object, however, occupies a region, even though only its front surface may generate a return from a given viewpoint. This distinction is important because LiDAR measurements often capture only object boundaries or partial surfaces, while occupancy mapping aims to recover spatially coherent occupied support~\cite{onen2024clusteredsparsity}. If we use $\mathbf b$ as the map variable, the Cartesian coupling would act on visible stopping evidence rather than on the occupied support. To separate visible stopping evidence from occupied support, we introduce a polar latent occupancy field.

We denote this polar latent field by $\mathbf{M}_p=[m_{n,r}]\in\mathbb{R}^{N\times R}$ and its stacked vector by $\mathbf m_p=\operatorname{vec}(\mathbf M_p)\in\mathbb{R}^{NR}$. We interpret $\mathbf{m}_p$ as an occupancy-support field in polar coordinates.
Unlike a conventional occupancy map directly using $\mathbf b$, which assigns high occupancy only to the first visible return along a ray,  $\mathbf{m}_p$ may retain high values throughout the interior of an object. Thus, larger values of $\mathbf{m}_p$ correspond to stronger evidence that the associated region is occupied.

The ray-stop probabilities are then obtained from a directed boundary response of this latent field.
This is similar in spirit to implicit surface rendering, where a latent occupancy or geometry field is converted into a visible surface response along each ray~\cite{niemeyer2020differentiable,wang2021neus}.
Along a fixed azimuth, the desired response is one-sided: it should activate when the ray moves from a low-occupancy region to a higher-occupancy region, but not inside a flat occupied interior or at a decreasing transition. We therefore let
\begin{equation}
\label{eq:b_from_mp}
\mathbf{b}(\mathbf{m}_p)
=
\operatorname{ReLU}\!\left(\mathbf{m}_p-\mathbf{S}_N\mathbf{m}_p\right),
\end{equation} where $\mathbf{S}_N$ is defined in~\eqref{eq:S_N_definition}.
The ReLU keeps positive radial changes and suppresses flat or decreasing regions. This mapping is intentionally many-to-one, since different occupied interiors can produce the same visible stopping response.
Combined with the polar forward sensor model in~\eqref{eq:yhat_series}, this parameterisation makes the predicted return histogram a function of the latent polar field, $\hat{\mathbf y}(\mathbf b(\mathbf m_p))$.

The final occupancy map is required on a Cartesian BEV grid. We therefore introduce a Cartesian latent map $\mathbf{M}_c\in\mathbb{R}^{H\times W}$, with stacked vector $\mathbf{m}_c=\operatorname{vec}(\mathbf{M}_c)\in\mathbb{R}^{HW}$. This map carries the Cartesian regularisation and is used as the final BEV output. The overlap term below couples it to the polar latent field, so the ray-domain fit can inform the Cartesian map.

\subsection{Soft polar--Cartesian coupling}
\label{sec:coupling}

The two latent fields describe the same scene on two different grids. The polar grid is aligned with the LiDAR observation process, while the Cartesian grid is aligned with the final BEV map. To connect them, we precompute a sparse overlap matrix $\mathbf{Q}\in\mathbb{R}_+^{(NR)\times(HW)}$, where each entry $Q_{ij}$ is the normalized overlap area between polar cell $i$ and Cartesian cell $j$. Since the two grids cover the same ground plane, we encourage their latent values to agree where the cells overlap:
\begin{equation}
\label{eq:map_link}
\mathcal{L}_{\mathrm{map}}(\mathbf{m}_p,\mathbf{m}_c)
=
\sum_{i=1}^{NR}
\sum_{j=1}^{HW}
Q_{ij}\,(m_{p,i}-m_{c,j})^2 .
\end{equation}
This term is an overlap-weighted squared mismatch between two discretisations of the same latent field. It can also be written as a quadratic form with a bipartite graph Laplacian:
\begin{equation}
\label{eq:map_link_block}
\mathcal{L}_{\mathrm{map}}
=
\begin{bmatrix}
\mathbf{m}_p\\
\mathbf{m}_c
\end{bmatrix}^{\!\top}
\begin{bmatrix}
\operatorname{Diag}(\mathbf{Q}\mathbf{1}) & -\mathbf{Q}\\
-\mathbf{Q}^{\top} & \operatorname{Diag}(\mathbf{Q}^{\top}\mathbf{1})
\end{bmatrix}
\begin{bmatrix}
\mathbf{m}_p\\
\mathbf{m}_c
\end{bmatrix}.
\end{equation}

\subsection{Regularisation}
\label{sec:regularisation}

We regularise the Cartesian latent map with anisotropic total variation and log-sparsity. The former promotes spatially coherent support with sharp boundaries, while the latter suppresses diffuse low-level responses.

\paragraph{Cartesian perimeter}
We use an anisotropic total-variation penalty on the Cartesian latent map:
\begin{equation}
\label{eq:tv}
\mathcal{L}_{\mathrm{perim}}(\mathbf{M}_c)
=
\bigl(\|\nabla_x \mathbf{M}_c\|_1+\|\nabla_y \mathbf{M}_c\|_1\bigr),
\end{equation}
where $\nabla_x$ and $\nabla_y$ are forward differences. This prior encourages piecewise-constant regions while preserving sharp discontinuities.

\paragraph{Cartesian sparsity}
We also include a log-sparsity penalty on the Cartesian latent field:
\begin{equation}
\label{eq:sparse}
{
\mathcal{L}_{\mathrm{sparse}}(\mathbf{m}_c)
=
\,
\delta
\sum_{j=1}^{HW}
\log\left(
1+\frac{|m_{c,j}|}{\delta}
\right),
}
\end{equation}
where $\delta>0$ controls the shape of the penalty. This term suppresses diffuse low-level responses, while the total-variation term promotes spatial grouping of neighbouring cells.

\subsection{Overall objective}
\label{sec:objective}

The objective combines the ray fitting loss in~\eqref{eq:ray_loss}, the overlap coupling in~\eqref{eq:map_link}, and the Cartesian regularisers in~\eqref{eq:tv}--\eqref{eq:sparse}. We jointly estimate $(\mathbf{M}_p,\mathbf{M}_c)$ by minimising
\begin{equation}
\label{eq:joint_objective}
\min_{\mathbf{M}_p,\mathbf{M}_c}\;
\begin{aligned}
&
\lambda_{\mathrm{ray}}
\mathcal{L}_{\mathrm{ray}}\bigl(\mathbf{b}(\mathbf{m}_p)\bigr)
+
\lambda_{\mathrm{map}}
\mathcal{L}_{\mathrm{map}}(\mathbf{m}_p,\mathbf{m}_c)
\\
&
+
\lambda_{\mathrm{perim}}
\mathcal{L}_{\mathrm{perim}}(\mathbf{M}_c)
+
\lambda_{\mathrm{sparse}}
\mathcal{L}_{\mathrm{sparse}}(\mathbf{m}_c).
\end{aligned}
\end{equation}
This objective keeps both roles active during optimisation. The polar map explains the ray-domain return counts, while the Cartesian map remains an independently regularised BEV representation.

We initialise the polar field from the ray-wise maximum-likelihood estimate
\begin{equation}
\label{eq:polar_boundary_initialisation}
b_{n,r}^{(0)}
=
\begin{cases}
\dfrac{y_{n,r}}
{\displaystyle\sum_{r'=r}^{R}y_{n,r'}},
&
\displaystyle\sum_{r'=r}^{R}y_{n,r'}>0,
\\[8pt]
0,
&
\text{otherwise}.
\end{cases}
\end{equation}
Starting from $m_{n,0}^{(0)}=0$, the polar field is constructed recursively as
\begin{equation}
\label{eq:polar_field_initialisation}
m_{n,r}^{(0)}
=
\begin{cases}
m_{n,r-1}^{(0)}+b_{n,r}^{(0)},
&
b_{n,r}^{(0)}>0,
\\
0,
&
b_{n,r}^{(0)}=0.
\end{cases}
\end{equation}
The positive radial differences of this field recover the initial ray-stop
probabilities $\mathbf b^{(0)}$. The Cartesian field is initialised to a
constant value, after which both latent fields are jointly optimised.

%% file: tikz/method/ray_stop_recursion.tex
\begin{tikzpicture}[scale=0.95, line cap=round, line join=round, >=Latex]
  \tikzset{
    flowBox/.style={
      draw=black!60,
      fill=gray!6,
      rounded corners=2pt,
      font=\scriptsize,
      inner sep=3pt,
      align=center
    },
    sourceBox/.style={
      draw=black!70,
      fill=gray!10,
      rounded corners=2pt,
      font=\scriptsize,
      inner sep=3pt,
      align=center
    },
    passArrow/.style={-{Latex[length=2mm]}, draw=blue!75!black, line width=0.85pt},
    stopArrow/.style={-{Latex[length=2mm]}, draw=red!75!black, line width=0.85pt}
  }

  \draw[->, line width=0.8pt] (-6.9,2.05) -- (6.9,2.05);
  \node[font=\scriptsize] at (-6.35,2.30) {near};
  \node[font=\scriptsize] at (6.35,2.30) {far};
  \node[font=\scriptsize] at (0.00,2.30) {$r$ increases};

  \node[sourceBox, text width=1.55cm] (x0)   at (-5.6,1.25) {$x_{n,0}$\\[-0.15em]\scriptsize source};
  \node[flowBox, text width=1.20cm]   (x1)   at (-3.2,1.25) {$x_{n,1}$};
  \node[flowBox, text width=1.20cm]   (x2)   at (-0.8,1.25) {$x_{n,2}$};
  \node[font=\large]                  (dots) at (1.30,1.25) {$\cdots$};
  \node[flowBox, text width=1.45cm]   (xRm1) at (3.5,1.25) {$x_{n,R-1}$};
  \node[flowBox, text width=1.20cm]   (xR)   at (5.9,1.25) {$x_{n,R}$};

  \node[flowBox, text width=2.10cm] (y1)    at (-5.6,0.00) {$\hat y_{n,1}$\\[-0.2em]$=b_{n,1}x_{n,0}$};
  \node[flowBox, text width=2.10cm] (y2)    at (-3.2,0.00) {$\hat y_{n,2}$\\[-0.2em]$=b_{n,2}x_{n,1}$};
  \node[flowBox, text width=2.10cm] (y3)    at (-0.8,0.00) {$\hat y_{n,3}$\\[-0.2em]$=b_{n,3}x_{n,2}$};
  \node[font=\large]                (dotsy) at (1.30,0.00) {$\cdots$};
  \node[flowBox, text width=2.25cm] (yR)    at (3.5,0.00) {$\hat y_{n,R}$\\[-0.2em]$=b_{n,R}x_{n,R-1}$};

  \coordinate (midL) at (0.50,1.25);
  \coordinate (midR) at (2.05,1.25);

  \draw[passArrow]
    (x0.east) -- node[midway, above=2pt, font=\scriptsize, text=blue!75!black] {$1-b_{n,1}$} (x1.west);
  \draw[passArrow]
    (x1.east) -- node[midway, above=2pt, font=\scriptsize, text=blue!75!black] {$1-b_{n,2}$} (x2.west);

  \draw[passArrow] (x2.east) -- (midL);
  \draw[passArrow] (midR) -- (xRm1.west);

  \draw[passArrow]
    (xRm1.east) -- node[midway, above=2pt, font=\scriptsize, text=blue!75!black] {$1-b_{n,R}$} (xR.west);

  \draw[stopArrow]
    (x0.south) -- node[midway, left, font=\scriptsize, text=red!75!black] {$b_{n,1}$} (y1.north);
  \draw[stopArrow]
    (x1.south) -- node[midway, left, font=\scriptsize, text=red!75!black] {$b_{n,2}$} (y2.north);
  \draw[stopArrow]
    (x2.south) -- node[midway, left, font=\scriptsize, text=red!75!black] {$b_{n,3}$} (y3.north);
  \draw[stopArrow]
    (xRm1.south) -- node[midway, left, font=\scriptsize, text=red!75!black] {$b_{n,R}$} (yR.north);

\end{tikzpicture}

%% file: tikz/method/polar_operator.tex
\definecolor{cA}{RGB}{227,237,252}
\definecolor{cB}{RGB}{232,244,236}
\definecolor{cC}{RGB}{250,238,224}
\definecolor{cD}{RGB}{241,233,248}
\definecolor{cAline}{RGB}{94,132,186}
\definecolor{cBline}{RGB}{99,156,110}
\definecolor{cCline}{RGB}{195,135,77}
\definecolor{cDline}{RGB}{156,107,176}

\input{tikz/method/polar_operator_scene.tex}

\begin{tikzpicture}[x=0.82cm,y=0.82cm,line cap=round,line join=round,>=Latex]
\path[use as bounding box] (0,-1.25) rectangle (20.3,6.15);

\def\boxBottom{1.55}
\def\boxTop{5.75}
\def\captionY{-0.72}
\def\formulaY{0.45}

\begin{scope}[shift={(0.0,0.0)}]
  \begin{scope}[shift={(0.0,\boxBottom)}, scale=0.235]
    \begin{scope}
      \clip (0,0) rectangle (18,18);
      \tikzset{ogmUnknown/.style={},ogmFree/.style={},ogmGrid/.style={draw=none}}
      \OGMRaysDrawMap
      \tikzset{
        ogmPolarRing/.style={draw=black, line width=0.28pt, opacity=0.30},
        ogmPolarSpoke/.style={draw=black, line width=0.28pt, opacity=0.30, dashed}
      }

      \foreach \r in {2,4,...,16} {\draw[ogmPolarRing] (ogmSensor) circle[radius=\r];}
      \foreach \ang in {-180,-160,...,180} {\draw[ogmPolarSpoke] (ogmSensor) -- ($(ogmSensor)+(\ang:16.8)$);}

      \def\angA{-70}
      \def\angB{-50}
      \path[fill=cA, fill opacity=0.65, draw=cAline, line width=0.50pt]
        ($(ogmSensor)+(\angA:0)$) -- ($(ogmSensor)+(\angA:2)$)
        arc[start angle=\angA,end angle=\angB,radius=2] -- cycle;
      \path[fill=cB, fill opacity=0.65, draw=cBline, line width=0.50pt]
        ($(ogmSensor)+(\angA:2)$)
        arc[start angle=\angA,end angle=\angB,radius=2]
        -- ($(ogmSensor)+(\angB:4)$)
        arc[start angle=\angB,end angle=\angA,radius=4] -- cycle;
      \path[fill=cC, fill opacity=0.65, draw=cCline, line width=0.50pt]
        ($(ogmSensor)+(\angA:4)$)
        arc[start angle=\angA,end angle=\angB,radius=4]
        -- ($(ogmSensor)+(\angB:6)$)
        arc[start angle=\angB,end angle=\angA,radius=6] -- cycle;
      \path[fill=cD, fill opacity=0.65, draw=cDline, line width=0.50pt]
        ($(ogmSensor)+(\angA:6)$)
        arc[start angle=\angA,end angle=\angB,radius=6]
        -- ($(ogmSensor)+(\angB:8)$)
        arc[start angle=\angB,end angle=\angA,radius=8] -- cycle;

      \foreach \x/\y in \OGMRaysOccCells {\path[fill=black] (\x,\y) rectangle ++(1,1);}
      \foreach \x/\y in \OGMRaysOccCells {\draw[draw=black!67, line width=0.25pt] (\x,\y) rectangle ++(1,1);}

      \begin{scope}[shift={(3.00,11.35)}, rotate=20]
        \path[draw=black!60, fill=black!15, rounded corners=0.25]
          (-1.4,-0.6) rectangle (1.4,0.6);
        \path[fill=black!75, rounded corners=0.2]
          (-0.9,-0.35) rectangle (0.55,0.35);
        \path[fill=black!45, rounded corners=0.18]
          (0.55,-0.35) rectangle (1.25,0.35);
        \path[fill=black] (-1.05,-0.68) rectangle (-0.55,-0.58);
        \path[fill=black] ( 0.55,-0.68) rectangle ( 1.05,-0.58);
        \path[fill=black] (-1.05, 0.58) rectangle (-0.55, 0.68);
        \path[fill=black] ( 0.55, 0.58) rectangle ( 1.05, 0.68);
      \end{scope}

      \draw[red!85, line width=0.78pt, opacity=0.9] (ogmSensor) -- (8.404,4.643);
      \path[fill=red!85] (8.404,4.643) circle[radius=0.14];
      \node[font=\scriptsize, anchor=south west, fill=white, inner sep=1pt] at (10.0,1.0) {azimuth $n$};
    \end{scope}
  \end{scope}

  \node[font=\small] at (2.35,\captionY) {(a) One ray in the polar grid};
\end{scope}

\draw[->, black!60, line width=0.55pt] (4.95,3.65) -- (5.85,3.65);

\begin{scope}[shift={(6.25,0.0)}]
  \draw[black!55, line width=0.45pt] (0,\boxBottom) rectangle (3.6,\boxTop);
  \foreach \x in {0.9,1.8,2.7} {
    \draw[black!22, line width=0.35pt] (\x,\boxBottom) -- (\x,\boxTop);
  }
  \foreach \y in {2.39,3.23,4.07,4.91} {
    \draw[black!22, line width=0.35pt] (0,\y) -- (3.6,\y);
  }

  \fill[cA] (0,4.07) rectangle (0.9,4.91);
  \fill[cB] (0.9,4.07) rectangle (1.8,4.91);
  \fill[cC] (1.8,4.07) rectangle (2.7,4.91);
  \fill[cD] (2.7,4.07) rectangle (3.6,4.91);

  \draw[cAline, line width=0.45pt] (0,4.07) rectangle (0.9,4.91);
  \draw[cBline, line width=0.45pt] (0.9,4.07) rectangle (1.8,4.91);
  \draw[cCline, line width=0.45pt] (1.8,4.07) rectangle (2.7,4.91);
  \draw[cDline, line width=0.45pt] (2.7,4.07) rectangle (3.6,4.91);

  \node[font=\scriptsize] at (0.45,4.49) {$y_{n,1}$};
  \node[font=\scriptsize] at (1.35,4.49) {$y_{n,2}$};
  \node[font=\scriptsize] at (2.25,4.49) {$y_{n,3}$};
  \node[font=\scriptsize] at (3.15,4.49) {$y_{n,4}$};

  \node[font=\scriptsize, anchor=east] at (-0.12,4.49) {$n$};
  \node[font=\scriptsize, anchor=north] at (0.45,\boxBottom-0.10) {$r=1$};
  \node[font=\scriptsize, anchor=north] at (1.35,\boxBottom-0.10) {$2$};
  \node[font=\scriptsize, anchor=north] at (2.25,\boxBottom-0.10) {$3$};
  \node[font=\scriptsize, anchor=north] at (3.15,\boxBottom-0.10) {$4$};

  \node[font=\small] at (1.80,\formulaY) {$\mathbf{Y}=[y_{n,r}] \in \mathbb{R}_+^{N\times R}$};
  \node[font=\small] at (1.80,\captionY) {(b) Polar histogram};
\end{scope}

\draw[->, black!60, line width=0.55pt] (10.15,3.65) -- (11.05,3.65);

\begin{scope}[shift={(11.45,0.0)}]
  \draw[black!55, line width=0.45pt] (0,\boxBottom) rectangle (1.60,\boxTop);

  \fill[cA] (0,5.38) rectangle (1.60,5.64);
  \fill[cB] (0,4.20) rectangle (1.60,4.46);
  \fill[cC] (0,3.02) rectangle (1.60,3.28);
  \fill[cD] (0,1.84) rectangle (1.60,2.10);

  \draw[cAline, line width=0.45pt] (0,5.38) rectangle (1.60,5.64);
  \draw[cBline, line width=0.45pt] (0,4.20) rectangle (1.60,4.46);
  \draw[cCline, line width=0.45pt] (0,3.02) rectangle (1.60,3.28);
  \draw[cDline, line width=0.45pt] (0,1.84) rectangle (1.60,2.10);

  \node[font=\scriptsize] at (0.80,5.51) {$y_{n,1}$};
  \node[font=\scriptsize] at (0.80,4.33) {$y_{n,2}$};
  \node[font=\scriptsize] at (0.80,3.15) {$y_{n,3}$};
  \node[font=\scriptsize] at (0.80,1.97) {$y_{n,4}$};

  \node[font=\large, text=black!50] at (0.80,4.92) {$\vdots$};
  \node[font=\large, text=black!50] at (0.80,3.74) {$\vdots$};
  \node[font=\large, text=black!50] at (0.80,2.56) {$\vdots$};

  \draw[<->, black!45, line width=0.35pt]
    (1.92,5.38) -- node[right=2pt, font=\scriptsize] {$N\!-\!1$} (1.92,4.46);
  \draw[<->, black!45, line width=0.35pt]
    (1.92,4.20) -- node[right=2pt, font=\scriptsize] {$N\!-\!1$} (1.92,3.28);
  \draw[<->, black!45, line width=0.35pt]
    (1.92,3.02) -- node[right=2pt, font=\scriptsize] {$N\!-\!1$} (1.92,2.10);

  \node[font=\small] at (0.80,\formulaY) {$\mathbf{y}=\operatorname{vec}(\mathbf{Y})$};
  \node[font=\small] at (0.80,\captionY) {(c) Stacked vector};
\end{scope}

\begin{scope}[shift={(15.55,0.0)}]
  \draw[black!55, line width=0.45pt] (0.05,\boxBottom) rectangle (5.25,\boxTop);

  \fill[cA] (0.61,4.96) rectangle (0.89,5.24);
  \fill[cB] (1.66,3.91) rectangle (1.94,4.19);
  \fill[cC] (2.71,2.86) rectangle (2.99,3.14);
  \fill[cD] (3.76,1.81) rectangle (4.04,2.09);

  \draw[cAline, line width=0.45pt] (0.61,4.96) rectangle (0.89,5.24);
  \draw[cBline, line width=0.45pt] (1.66,3.91) rectangle (1.94,4.19);
  \draw[cCline, line width=0.45pt] (2.71,2.86) rectangle (2.99,3.14);
  \draw[cDline, line width=0.45pt] (3.76,1.81) rectangle (4.04,2.09);

  \node[font=\scriptsize, anchor=west] at (1.10,5.10) {$b_{n,1}$};
  \node[font=\scriptsize, anchor=west] at (2.15,4.05) {$b_{n,2}$};
  \node[font=\scriptsize, anchor=west] at (3.20,3.00) {$b_{n,3}$};
\node[font=\scriptsize, anchor=west] at (4.20,1.95) {$b_{n,4}$};
  \node[font=\small] at (2.15,\formulaY) {$\mathbf{D}_b=\operatorname{Diag}(\mathbf{b})$};
  \node[font=\small] at (2.15,\captionY) {(d) Stop-probability diagonal};
\end{scope}

\end{tikzpicture}

%% file: sections/04_experiments.tex
\begin{figure*}[!t]
    \centering
    \begin{tikzpicture}
        \node[anchor=base west, inner sep=0] (img) at (0,0)
        {\includegraphics[width=\textwidth]{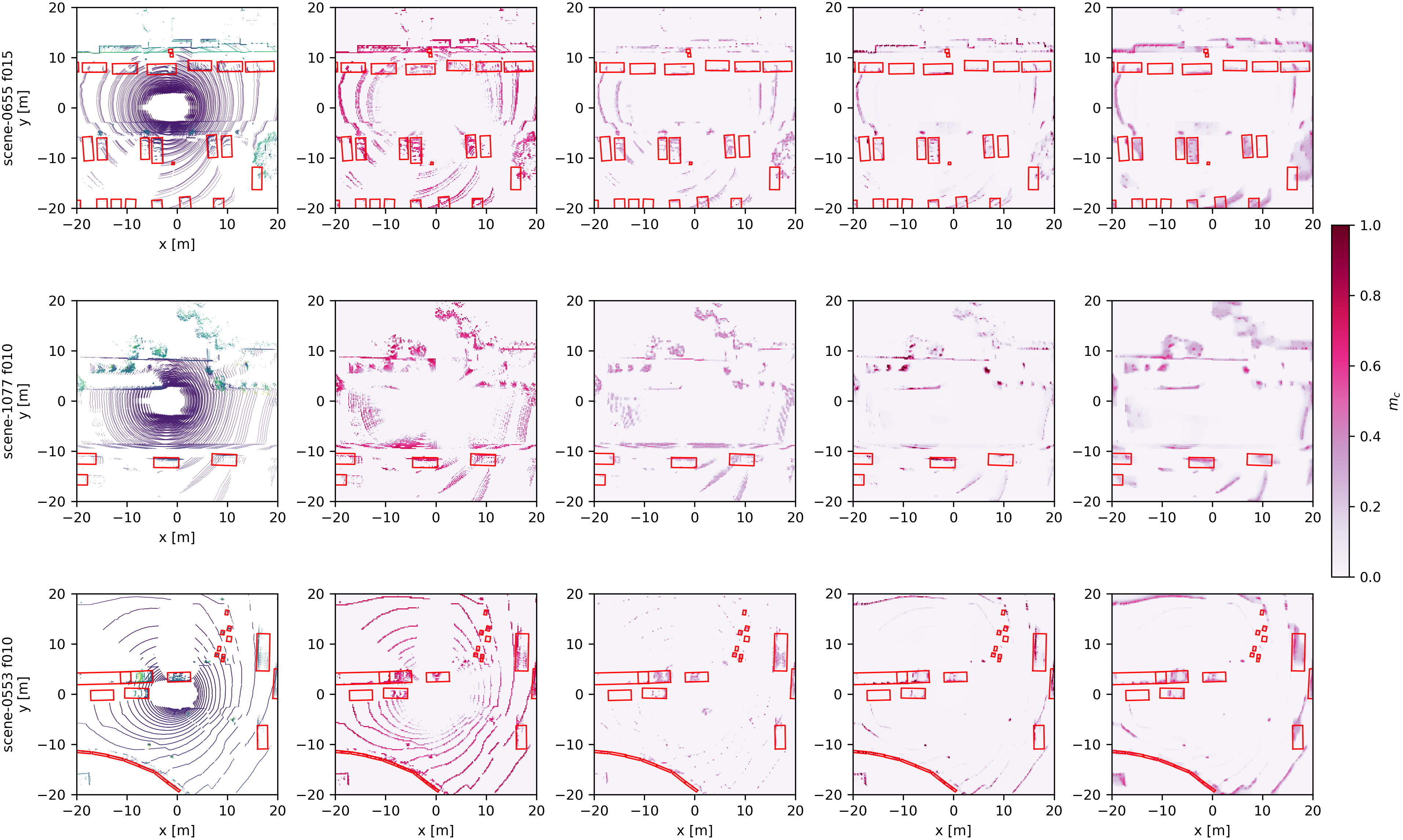}};

        \begin{scope}[x={(img.south east)},y={(img.north west)}]
            \node[anchor=base, font=\small] at (0.12,1.018) {Input LiDAR sweeps};
            \node[anchor=base, font=\small] at (0.31,1.018) {ISM};
            \node[anchor=base, font=\small] at (0.50,1.018) {2D NDT};
            \node[anchor=base, font=\small] at (0.69,1.018) {\textsc{D2-OGM} (fixed $\mathbf m_p$)};
            \node[anchor=base, font=\small] at (0.88,1.018) {Full \textsc{D2-OGM}};
        \end{scope}
    \end{tikzpicture}

    \caption[Qualitative comparison on representative nuScenes frames.]{
    Qualitative comparison on representative nuScenes frames. Each row shows one frame. Columns show the input LiDAR sweeps with ground-truth boxes, Cartesian inverse sensor model (ISM)~\cite{thrun2005probabilistic,bresenham1965algorithm}, 2D NDT~\cite{schulz2018efficient}, \textsc{D2-OGM} with fixed $\mathbf m_p$, and the full \textsc{D2-OGM} Cartesian map.
    }
    \label{fig:qual_selected_frames}
\end{figure*}
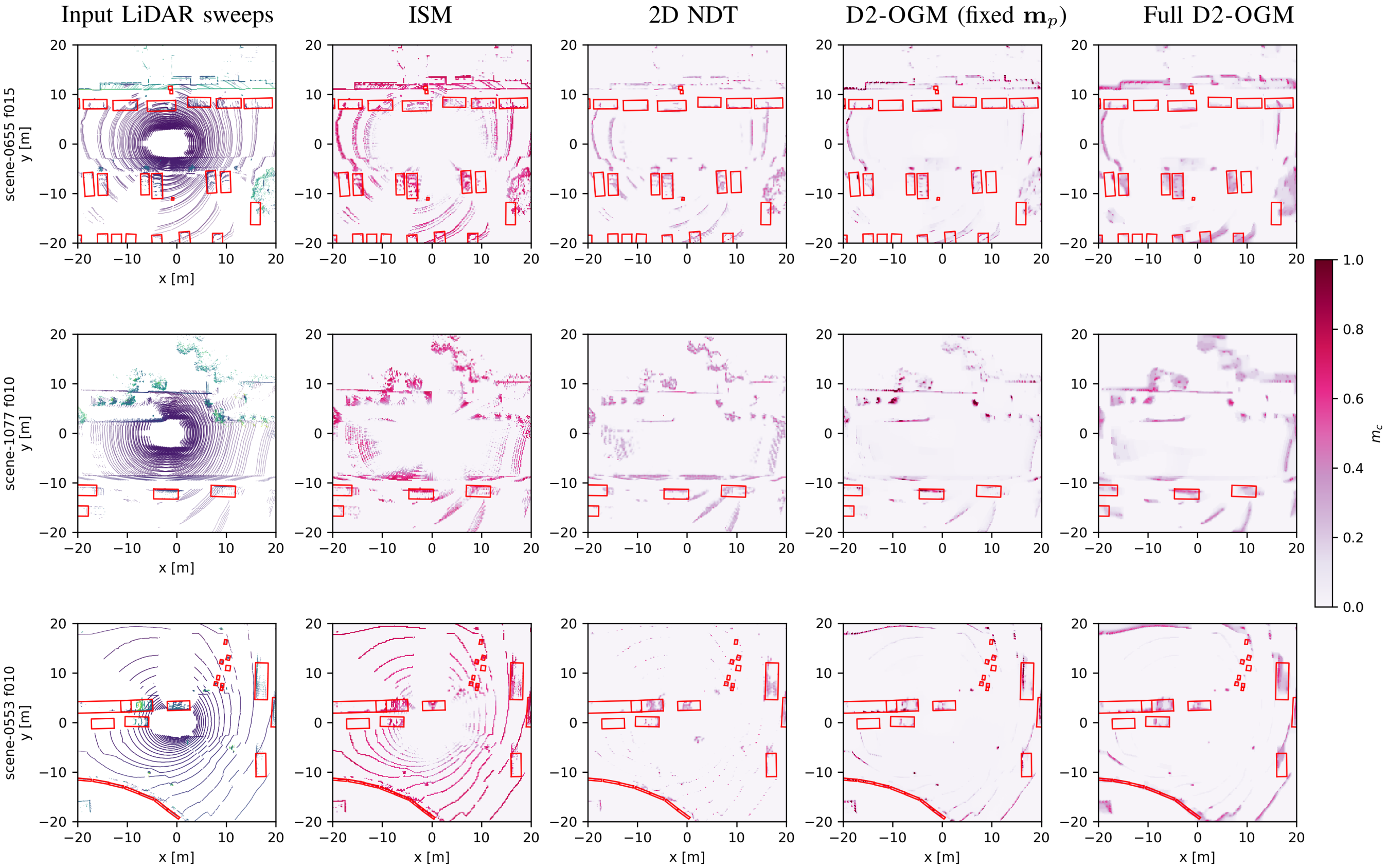
\section{Experiments}
\label{sec:experiments}

We evaluate the proposed method on the full nuScenes v1.0-trainval dataset~\cite{caesar2020nuscenes}. For each frame, all methods use five LiDAR sweeps and retain returns within a $40\,\mathrm{m}\times40\,\mathrm{m}$ square region around the ego vehicle and the ego-frame height interval $[-0.5,10]$ m. The resulting maps use the same ego-frame coordinate system and a $200\times200$ bird's-eye-view (BEV) grid over this region. Ground-truth 3D boxes are projected onto the ground plane and rasterised on the same Cartesian grid.
We compare \textsc{D2-OGM} with two training-free Cartesian baselines and an ablation of \textsc{D2-OGM} for analysing the effect of joint optimisation.

The Cartesian inverse sensor model (ISM) baseline follows the standard Cartesian ray-traversal update used in occupancy grid mapping~\cite{thrun2005probabilistic,bresenham1965algorithm}. The second Cartesian baseline is two-dimensional normal distribution transform (2D NDT) mapping~\cite{schulz2018efficient}. In addition to occupancy evidence, 2D NDT models the local spatial distribution of LiDAR returns in the Cartesian map using normal-distribution statistics. These two baselines represent methods that use the Cartesian grid for both roles: range evidence is accumulated directly on the Cartesian map, and the same map is used as the final BEV occupancy output.

The two Cartesian baselines show the performance of handling range evidence directly in a BEV occupancy grid. To isolate the role of joint optimisation in our formulation, we also evaluate \textsc{D2-OGM} (fixed $\mathbf m_p$). This ablation uses the polar estimate $\mathbf m_p^{(0)}$ defined in~\eqref{eq:polar_boundary_initialisation}--\eqref{eq:polar_field_initialisation}, keeps it fixed, and optimises only the Cartesian map using the overlap coupling and Cartesian regularisers. Since $\mathbf m_p$ is fixed during optimization, the comparison measures the benefit of jointly updating the polar and Cartesian latent fields.

For implementation details and parameter settings, please refer to the \href{https://github.com/asil-lab/D2-OGM}{D2-OGM repository}. We tune the fixed-$\mathbf m_p$ and full variants separately on nuScenes mini, using intersection-over-union (IoU) as the primary selection metric, and use the selected hyperparameters unchanged for the full dataset.

We report mean intersection over bounding box (IoBB), Intersection-over-union (IoU), precision, recall, and Scan NMSE.
For comparison, we threshold each continuous map output to obtain a binary occupancy map.
Since dense occupancy ground truth is unavailable, we use the union of rasterised ground-truth boxes as reference occupied support. For each frame, IoBB averages the fraction of each ground-truth box covered by predicted occupied cells. IoU measures the overlap between the predicted and reference support. Precision measures the fraction of the predicted support inside the reference. Recall measures the fraction of the reference support that is recovered. Scan NMSE compares the nearest-hit range scans of the prediction and the rasterised ground-truth boxes over azimuth bins with a ground-truth hit.
All five metrics are computed for each frame and then averaged over the evaluation set.

\subsection{Qualitative comparison}

Figure~\ref{fig:qual_selected_frames} shows representative nuScenes frames. Each row shows the input LiDAR sweeps with ground-truth boxes, the Cartesian ISM baseline~\cite{thrun2005probabilistic,bresenham1965algorithm}, the 2D NDT~\cite{schulz2018efficient} result, \textsc{D2-OGM} (fixed $\mathbf m_p$) and the full \textsc{D2-OGM} Cartesian map.
In these frames, our method produces more continuous yet compact occupied support than the baselines, especially around visible object boundaries and elongated scene structures. The Cartesian baselines preserve many scan-like fragments because ray-traversal evidence is written directly into square BEV cells without a separate support field to consolidate local returns. The fixed-$\mathbf m_p$ variant is also sparse and fragmented because the polar representation remains unchanged during Cartesian refinement, whereas the full method can adjust both domains to recover more complete object and boundary support.

\subsection{Quantitative evaluation}

We compare ISM, 2D NDT, \textsc{D2-OGM} (fixed $\mathbf m_p$), and the full \textsc{D2-OGM} under the same evaluation protocol. The quantitative evaluation uses the full nuScenes v1.0-trainval dataset. To ensure a fair comparison, all outputs are evaluated on the same grid covering a $40\,\mathrm{m}\times40\,\mathrm{m}$ square region with resolution $200\times200$, and all metrics are computed on that shared grid.

\begin{table}[t]
    \centering
    \caption{Quantitative comparison on the nuScenes dataset.}
    \label{tab:trainval_eval}
    \small
    \setlength{\tabcolsep}{4.5pt}
    \resizebox{\columnwidth}{!}{
    \begin{tabular}{lccccc}
        \hline
        Method & IoBB $\uparrow$ & IoU $\uparrow$ & Prec. $\uparrow$ & Recall $\uparrow$ & Scan NMSE $\downarrow$ \\
        \hline
        ISM~\cite{thrun2005probabilistic}
        & 0.3363
        & 0.0711
        & 0.0998
        & 0.2856
        & 0.2546 \\
        2D NDT~\cite{schulz2018efficient}
        & 0.3670
        & 0.0844
        & 0.1238
        & 0.3294
        & 0.1812 \\

        \textsc{D2-OGM} (fixed $\mathbf m_p$)
        & 0.3312
        & 0.0940
        & \textbf{0.1482}
        & 0.2923
        & 0.1596 \\

        Full \textsc{D2-OGM}
        & \textbf{0.4534}
        & \textbf{0.1085}
        & 0.1387
        & \textbf{0.4473}
        & \textbf{0.1592} \\
        \hline
    \end{tabular}
    }
\end{table}

Table~\ref{tab:trainval_eval} reports the quantitative results. For the Cartesian baselines, 2D NDT improves over ISM across all five metrics, with higher IoBB, IoU, precision, and recall and lower Scan NMSE. Nevertheless, both Cartesian baselines recover less complete object support than Full \textsc{D2-OGM}, as reflected particularly by their lower IoBB and recall.

The fixed-$\mathbf m_p$ variant produces the most selective estimate. Compared with 2D NDT, it achieves slightly higher IoU and precision and a lower Scan NMSE, but its lower IoBB and recall indicate that this accuracy is obtained with less complete object support.
This behaviour is consistent with fixing the polar representation before Cartesian refinement.

Compared with the fixed-$\mathbf m_p$ variant, Full \textsc{D2-OGM} recovers more complete occupied support while maintaining comparable scan-space consistency, although its precision is slightly lower. Relative to 2D NDT, it improves IoBB, IoU, precision, and recall by $23.5\%$, $28.5\%$, $12.1\%$, and $35.8\%$, respectively, and reduces Scan NMSE by $12.2\%$.

%% file: sections/05_conclusion.tex
\section{Conclusion}
\label{sec:conclusion}

This paper presented a dual-domain formulation for LiDAR-based occupancy grid mapping. Instead of using a single Cartesian grid for both ray-wise observation modelling and map regularisation, the proposed method fits LiDAR returns in a polar observation domain and regularises the final occupancy support on a Cartesian BEV grid. Experiments on the nuScenes dataset show that \textsc{D2-OGM} improves occupied-support recovery and scan-space consistency over the Cartesian occupancy-grid baselines. Relative to the fixed polar ablation, joint optimisation recovers more complete occupied support while maintaining comparable scan-space consistency.
Future work will investigate an online extension to dynamic scenes, where estimates from the previous time steps are propagated and updated as new LiDAR sweeps arrive. Reusing the previous solution may reduce the cost of repeated optimisation and improve mapping accuracy by incorporating temporal changes into the occupancy estimate.